\pdfoutput=1
\documentclass[10pt,a4paper]{article}

\usepackage[nolinenumbers]{eklund-manuscript}
\DeclarePairedDelimiter{\norm}{\lVert}{\rVert}
\DeclarePairedDelimiter{\abs}{\lvert}{\rvert}

\DeclareMathOperator*{\argmin}{arg\,min}

\DeclareMathOperator{\GDF}{GDF}
\DeclareMathOperator{\SURE}{SURE}
\DeclareMathOperator{\MDP}{MDP}
\DeclareMathOperator{\MAE}{MAE}
\DeclareMathOperator{\Tr}{Tr}
\DeclareMathOperator{\divergence}{div}

\DeclareMathOperator{\std}{std}
\DeclareMathOperator{\SE}{SE}
\DeclareMathOperator{\varOp}{Var}

\newcommand{\expected}{\mathbb{E}}

\newcommand{\regParam}{\lambda}
\newcommand{\regParamFlat}{\regParam_{\mathrm{flat}}}

\newcommand{\opL}{\bm{L}}

\newcommand{\obsY}{\bm{y}}
\newcommand{\estX}{\hat{\bm{x}}}
\newcommand{\noiseEps}{\bm{\epsilon}}
\newcommand{\dimN}{N}
\newcommand{\probeB}{\bm{b}}
\newcommand{\pertTau}{\tau}

\newcommand{\noiseSigma}{\sigma}
\newcommand{\noiseSigmaMAD}{\widehat{\noiseSigma}_{\mathrm{MAD}}}
\newcommand{\anchorGDF}{p_{\mathrm{Tikh}}}

\newcommand{\mcGDF}{\GDF_{\mathrm{MC}}}
\newcommand{\surrGDF}{\GDF_{\mathrm{surr}}}
\newcommand{\mcSURE}{\SURE_{\mathrm{MC}}}

\newcommand{\mcMDP}{\MDP_{\mathrm{MC}}}

\newcommand{\tvnorm}[1]{\norm{#1}_{\mathrm{TV}}}

\newcommand{\cleanX}{\bm{x}^*}

\newcommand{\regParamOpt}{\regParam^*}
\newcommand{\regParamOptSurr}{\regParam^*_{\mathrm{surr}}}
\newcommand{\regParamOptMC}{\regParam^*_{\mathrm{MC}}}

\graphicspath{{figures/}}
\title{Amortized Generalized Degrees of Freedom \\ for Total Variation Denoising}
\date{\today}
\newcommand{\metadataPublicVersion}{\href{https://github.com/elkund/gdfnet-tvdenoise/tree/b1e88c4af92d24bf6855e94f792fe996db009a30}{\texttt{v0.4.0}}}
\newcommand{\metadataPublicRepoLink}{\url{https://github.com/elkund/gdfnet-tvdenoise}}
\author[1]{Tobias Eklund\thanks{\texttt{tobias.eklund@proton.me}}}
\author[2]{David Eklund\thanks{\texttt{david.eklund@ri.se}}}
\affil[1]{Stockholm, Sweden}
\affil[2]{RISE Research Institutes of Sweden, Stockholm, Sweden}
\newcommand{\metadataAuthorBlock}{\begin{tabular}[t]{@{}c@{}}Tobias Eklund\\\small Stockholm, Sweden\\\small\texttt{tobias.eklund@proton.me}\end{tabular}\hspace{3em}\begin{tabular}[t]{@{}c@{}}David Eklund\\\small RISE Research Institutes of Sweden\\\small Stockholm, Sweden\\\small\texttt{david.eklund@ri.se}\end{tabular}\par}

\newcommand{\expMissingValue}{\textbf{??}}
\AddToHook{env/tabularx/begin}{\renewcommand{\expMissingValue}{\textendash}}
\hypersetup{pdfsubject={Public artifacts: b1e88c4af92d24bf6855e94f792fe996db009a30}}

\begin{document}

\maketitle

\begin{abstract}
Generalized degrees of freedom (GDF) measure how strongly an estimator responds to perturbations of the observed data, and risk-based parameter selection rules depend on them.
For two-dimensional total variation (TV) denoising, GDF is typically estimated by Monte Carlo perturbation at the cost of many extra solves per candidate parameter.
We train a neural surrogate that predicts GDF from the observation and the regularization parameter, which moves this cost offline and leaves the TV solver unchanged.
On held-out images from four clinical imaging modalities, the predicted GDF agrees with the Monte Carlo reference ($R^2 = 0.996$).
Under both SURE and a modified discrepancy principle, the surrogate selects the same parameter in most sweeps, also at unseen image resolutions, and the remaining differences are of the order of the statistical error of the reference.
This proof of concept shows that a learned GDF predictor can replace Monte Carlo estimation in parameter selection, and the same approach applies to other estimators whose degrees of freedom are expensive to estimate.
\end{abstract}

\section{Introduction}\label{sec:intro}
Generalized degrees of freedom (GDF) extend degrees of freedom as a measure of model complexity from linear to general non-linear estimation.
Originally formulated by Ye~\cite{ye1998} and Efron~\cite{efron1986,efron2004}, GDF measures how strongly a fitted estimate responds to variations in the observed data.
The local sensitivity of the estimator is given by the Jacobian matrix of the fitted values with respect to the observations, and GDF is its expected trace\textemdash the expected divergence of the estimator~\cite{stein1981,ramani2008}.
This quantity is central to statistical inference and hyperparameter selection: goodness-of-fit tests, residual variance estimators, and predictive risk criteria all use the degrees of freedom to correct for the optimism of the fit.

Evaluating generalized degrees of freedom analytically ranges from trivial to intractable. 
For ordinary least-squares regression, the sensitivity matrix is the hat matrix, so GDF reduces to the usual parameter count~\cite{ye1998,efron1986}.
In any linear estimator, for example quadratic Tikhonov regularization, the sensitivity matrix is constant, and its trace can be evaluated in closed form from the eigenvalues of the linear smoother~\cite{craven1978}.
When the estimator is non-linear but smooth, as in penalized regression with a smooth link function, local linearization around the fitted solution yields a tractable analytical approximation~\cite{hastie2017,moody1992}.
Sparsity-promoting estimators such as soft wavelet thresholding and the lasso are piecewise linear, so their degrees of freedom simply count the active coordinates~\cite{donoho1995,zou2007,tibshirani2012}.
Yet more complex variational penalties such as two-dimensional isotropic total variation (TV)~\cite{rudin1992} still admit an analytical expression on the active gradient support, but evaluating it requires solving a large data-dependent linear system~\cite{vaiter2017}.
Many other estimators have no practical closed-form divergence, including regression trees~\cite{ye1998} and trained neural denoisers~\cite{gao2016}.
Consequently, analytical evaluation of GDF is unavailable or computationally prohibitive for many complex estimators and modeling procedures.

When analytical evaluation is infeasible, generalized degrees of freedom are typically approximated by randomized Monte Carlo estimation~\cite{ye1998,efron2004,ramani2008}.
In this approach, the estimator is treated as a black box: the observed data is perturbed with random noise probes and the trace of the sensitivity matrix is approximated via random perturbations across repeated fits.
Because it requires no analytical Jacobian, Monte Carlo estimation is widely used for statistical model selection~\cite{shen2002} and for parameter tuning in image reconstruction~\cite{ramani2008,deledalle2014,metzler2016}.
However, each random probe requires a full optimization solve.
Suppressing Monte Carlo variance across a parameter sweep is therefore a costly endeavor that accounts for most of the computation in parameter selection.

In this technical brief, we show that Monte Carlo GDF estimation for 2D isotropic TV denoising can be amortized offline with a neural surrogate.
This estimator provides a setting where analytical GDF evaluation is impractical at image scale, yet the degrees of freedom are directly needed for downstream parameter selection.
Rather than replacing the variational solver with a network that outputs restored images~\cite{zhang2017,gilton2021}, or training a network to regress a single regularization weight for a fixed loss~\cite{afkham2021}, we train the network only to replace the expensive Monte Carlo GDF computation.
Because this decouples sensitivity estimation from the selection rule, a single trained model can be used across different criteria without retraining.
We demonstrate this flexibility by selecting regularization parameters under both Stein's unbiased risk estimate (SURE)~\cite{stein1981} and a degrees-of-freedom-corrected Morozov discrepancy principle (MDP)~\cite{morozov1966,hall1987}.
The surrogate is evaluated against Monte Carlo reference GDF across four clinical imaging modalities through prediction parity, comparison of regularization trajectories, zero-shot resolution transfer, and parameter selection agreement under both SURE and MDP criteria.

\begin{figure*}
\includegraphics{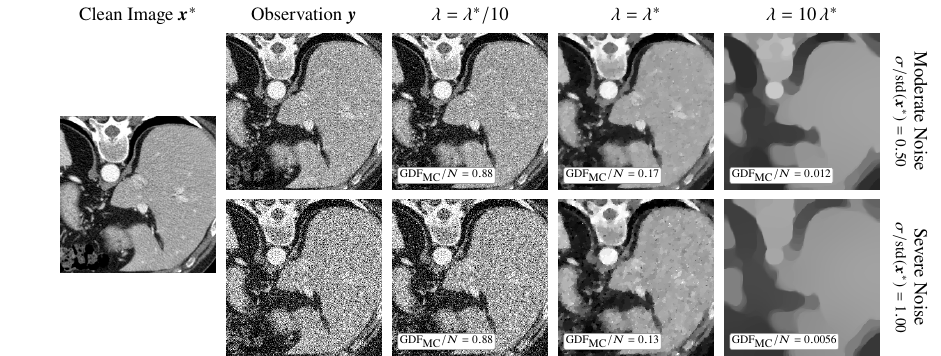}
\caption{\textbf{TV regularization and SURE minimization.}
TV reconstructions of an abdominal CT (LiTS) slice.
The rows show moderate and severe noise, with the clean image $\cleanX$ shared by both rows.
After the observation $\obsY$, the columns show under-regularized ($\regParam = \regParamOpt / 10$), optimally regularized ($\regParam = \regParamOpt$), and over-regularized ($\regParam = 10 \, \regParamOpt$) reconstructions.
In each row, $\regParamOpt$ minimizes SURE in~\eqref{eq:sure_risk}.}
\label{fig:regularization_path}

\end{figure*}

\section{Problem Formulation}\label{sec:problem_formulation}
We consider discrete linear image denoising governed by the forward observation model
\begin{equation}\label{eq:forward_model}
\obsY = \cleanX + \noiseEps,
\end{equation}
where $\obsY \in \mathbb{R}^{\dimN}$ is the noisy observation and $\cleanX \in \mathbb{R}^{\dimN}$ is the unknown clean image, each a flattened vector of $\dimN$ pixels.
The error $\noiseEps \sim \mathcal{N}(\bm{0}, \noiseSigma^2 \bm{I})$ is white Gaussian noise.
The reconstructed clean image is obtained by solving the convex optimization problem~\cite{rudin1992}
\begin{equation}\label{eq:tv_objective}
    \estX(\obsY; \regParam) = \argmin_{\bm{x} \in \mathbb{R}^{\dimN}} \left( \frac{1}{2} \norm{\obsY - \bm{x}}_2^2 + \regParam \tvnorm{\bm{x}}\right),
\end{equation}
where $\regParam > 0$ is the regularization parameter and $\tvnorm{\bm{x}}$ is the discrete isotropic total variation norm.
This norm is $\tvnorm{\bm{x}} = \sum_{i=1}^{\dimN} \norm{[\nabla \bm{x}]_i}_2$, where $[\nabla \bm{x}]_i \in \mathbb{R}^2$ holds the horizontal and vertical finite differences at pixel $i$.
The gradient is discretized with forward differences and Neumann (zero-flux) boundary conditions.
The regularization parameter controls the trade-off between noise suppression and edge preservation, thereby determining reconstruction quality (Figure~\ref{fig:regularization_path}).

The generalized degrees of freedom measure how strongly the reconstruction responds to perturbations of the observation~\cite{ye1998,efron2004}.
By Stein's lemma~\cite{stein1981}, the GDF of Ye and Efron~\cite{ye1998,efron2004} is the expected divergence of the reconstruction,
\begin{equation}\label{eq:gdf_definition}
    \GDF(\regParam) = \mathbb{E}_{\noiseEps}\left[ \sum_{i=1}^{\dimN} \frac{\partial \left[\estX(\obsY; \regParam)\right]_i}{\partial y_i} \right].
\end{equation}
The divergence $\divergence_{\obsY} \estX(\obsY; \regParam)$ evaluated at the observed $\obsY$ is therefore an unbiased estimate of GDF.
Throughout the paper, GDF refers to this estimate.
As $\regParam \to 0$, the reconstruction tends to the observation, so GDF tends to $\dimN$.
Above a finite threshold $\regParam_c(\obsY)$, the reconstruction is the mean image of $\obsY$, so the divergence equals 1 (Appendix~\ref{sec:appendix_truncation}).
In our tests, GDF always decreased monotonically in $\regParam$ between these two values.

We select the regularization parameter $\regParam$ using two statistical criteria that depend directly on the divergence at the observed $\obsY$.
Stein's unbiased risk estimate (SURE)~\cite{stein1981} approximates the mean squared error $\frac{1}{\dimN}\norm{\estX(\obsY; \regParam) - \cleanX}_2^2$ directly from the degraded observation by adding a sensitivity penalty to the data residual,
\begin{equation}\label{eq:sure_risk}
    \SURE(\regParam) = \frac{1}{\dimN} \norm{\obsY - \estX(\obsY; \regParam)}_2^2 - \noiseSigma^2 + \frac{2 \noiseSigma^2}{\dimN} \GDF(\regParam).
\end{equation}
The optimal regularization parameter thus minimizes SURE, $\regParamOpt = \argmin_{\regParam} \SURE(\regParam)$.
Figure~\ref{fig:regularization_path} shows reconstructions selected with the SURE criterion.
Morozov's discrepancy principle~\cite{morozov1966,phillips1962} selects the regularization parameter at which the mean squared residual $\frac{1}{\dimN}\norm{\obsY - \estX(\obsY; \regParam)}_2^2$ equals the noise variance $\noiseSigma^2$.
The usual division by $\dimN$ ignores the degrees of freedom consumed by the fit, so this classical form systematically over-smooths~\cite{hall1987}.
The modified discrepancy principle (MDP) instead divides the residual by the residual degrees of freedom, $\dimN$ minus the divergence at $\obsY$,
\begin{equation}\label{eq:mdp_criterion}
    \MDP(\regParam) = \frac{\norm{\obsY - \estX(\obsY; \regParam)}_2^2}{\noiseSigma^2 \left(\dimN - \GDF(\regParam)\right)}.
\end{equation}
The discrepancy principle targets $\MDP(\regParamOpt) = 1$.
For both criteria we treat the noise standard deviation $\noiseSigma$ as unknown, and estimate it from $\obsY$ using the standard wavelet median absolute deviation estimator~\cite{donoho1994} (Appendix~\ref{sec:appendix_selection_uncertainty}).

In standard practice, the divergence at the observed $\obsY$ is estimated via randomized Monte Carlo perturbation~\cite{ramani2008,deledalle2014},
\begin{equation}\label{eq:mc_divergence}
\mcGDF(\regParam) = \frac{1}{\pertTau M} \sum_{m=1}^{M} \probeB_m^{\top} \left( \estX(\obsY + \pertTau \probeB_m; \regParam) - \estX(\obsY; \regParam) \right),
\end{equation}
where $\probeB_m \sim \mathcal{N}(\bm{0}, \bm{I})$ are independent standard normal probe vectors and $\pertTau > 0$ is a small perturbation step size.
Evaluating~\eqref{eq:mc_divergence} requires $M$ additional perturbed solves of~\eqref{eq:tv_objective} at each candidate parameter.
A sweep over $S$ candidate values therefore costs $S(M + 1)$ optimization solves in total, compared with $S$ unperturbed solves for the reconstructions alone.

\section{Surrogate Model and Training}\label{sec:method}
The neural surrogate maps an observation $\obsY$ and a regularization parameter $\regParam$ directly to the normalized capacity $r = \GDF(\regParam) / \dimN \in [0, 1]$.
We denote the prediction of the network with learned weights $\bm{\theta}$ by $r_{\bm{\theta}}(\obsY, \regParam)$ and recover the predicted generalized degrees of freedom as $\surrGDF(\regParam) = \dimN \, r_{\bm{\theta}}(\obsY, \regParam)$.

\paragraph{Tikhonov anchor.}
The network receives the analytical degrees of freedom of linear Tikhonov regularization (with the quadratic penalty $\frac{\regParam}{2}\norm{\nabla \bm{x}}_2^2$) as an input feature.
Its sensitivity matrix $(\bm{I} + \regParam \nabla^{\top} \nabla)^{-1}$ does not depend on $\obsY$, and diagonalizes in a fixed orthogonal basis: the 2D discrete Fourier basis under periodic boundary conditions~\cite{vogel2002}, and the 2D discrete cosine basis under Neumann boundary conditions~\cite{ng1999}.
We use periodic boundary conditions, which yields the closed-form trace
\begin{equation}\label{eq:laplacian_anchor}
\anchorGDF(\regParam) = \sum_{u,v=0}^{\sqrt{N}-1} \frac{1}{1 + \regParam \mu_{u,v}},
\qquad
\mu_{u,v} = 4 \sin^2\!\left(\frac{\pi u}{\sqrt{N}}\right) + 4 \sin^2\!\left(\frac{\pi v}{\sqrt{N}}\right),
\end{equation}
where $\mu_{u,v} \geq 0$ are the eigenvalues of $\nabla^{\top} \nabla$, the negative 2D discrete Laplacian.
This anchor feature encodes the correct monotonic and asymptotic behavior, so the network only needs to learn the additional capacity compression shaped by image-specific edge content and the non-smooth TV penalty.

\paragraph{Network architecture.}
The surrogate is a fully convolutional network with 91\,745\ learned parameters.
Its inputs are the observation $\obsY$ and two standardized scalar features, $\log_{10} \regParam$ and $\anchorGDF(\regParam) / \dimN$.
Each scalar feature is copied to a constant image channel and stacked with $\obsY$.
An initial $3 \times 3$ convolution maps this stack to $32$ channels, followed by $4$ residual blocks~\cite{he2016}.
Each block applies a dilated $3 \times 3$ convolution~\cite{yu2016} and a standard $3 \times 3$ convolution with SiLU activations~\cite{elfwing2018}, plus a skip connection from the block input.
The dilation rates $1, 2, 4, 8$ widen the receptive field from block to block.
A two-layer perceptron also maps the scalar features to a per-channel scale and shift for each block, which modulate the output of its dilated convolution (FiLM~\cite{perez2018}).
A final $1 \times 1$ convolution and a sigmoid give one value in $[0, 1]$ per pixel, and the mean of these values is the prediction $r_{\bm{\theta}}(\obsY, \regParam)$.
Training supervises only this mean, so the per-pixel values are not estimates of the individual divergence terms $\partial \hat{x}_i / \partial y_i$.
No layer depends on the image size, so the same weights accept observations of any spatial resolution.

\paragraph{Clinical image corpus.}
Clean reference images come from four clinical imaging modalities: abdominal CT from LiTS~\cite{bilic2023liver}, and colon pathology, chest X-ray, and blood cell microscopy from the MedMNIST+ release of MedMNIST~v2~\cite{yang2023medmnist}.\footnote{\url{https://github.com/MedMNIST/MedMNIST/blob/main/on_medmnist_plus.md}}
We take CT from LiTS because the MedMNIST+ CT sets contain upsampled images.
Our corpus contains each modality at $64 \times 64$, $128 \times 128$, and $224 \times 224$ pixels.
For the MedMNIST+ sets, we keep the published training, validation, and test splits.
We split LiTS by 3D patient scan, so that images from one scan fall in a single split.
Appendix~\ref{sec:appendix_data} details the preparation of each dataset.

\paragraph{Dataset generation.}
We generate $4000$ training and $700$ validation configurations at $64 \times 64$ pixels ($\dimN = 4096$).
Each configuration pairs a clean image $\cleanX$ with a relative noise level $\eta = \noiseSigma / \std(\cleanX)$ and a regularization parameter $\regParam$.
The clean image comes from one of the four clinical modalities, chosen with equal probability, and from the matching source split.
Its intensities are scaled to $[0, 1]$, and the RGB pathology and blood cell images are converted to grayscale with ITU-R BT.601 luminance weights.
The noise level is uniform on $[0.05, 1.0]$, and the regularization parameter is log-uniform on $[\ensuremath{1\times 10^{-4}}, 10]$.
Test configurations come from held-out data under the protocols in Section~\ref{sec:experiments}.
In all splits, the forward model in~\eqref{eq:forward_model} produces the observation $\obsY$.
We do not clip $\obsY$ to $[0, 1]$, because clipping truncates the Gaussian tails, violates Stein's lemma, and biases both the divergence reference in~\eqref{eq:mc_divergence} and the risk estimate in~\eqref{eq:sure_risk}.
The ``clean images'' are real acquisitions, so $\obsY$ carries their native acquisition noise in addition to the intentionally added noise.
We neglect this noise and treat each source image as the noise-free $\cleanX$, which slightly violates the premise of~\eqref{eq:forward_model}.

\paragraph{GDF reference label generation.}
We compute each reference label $r = \mcGDF(\regParam) / \dimN$ with the Monte Carlo estimator in~\eqref{eq:mc_divergence}.
For each configuration, the Chambolle--Pock primal-dual solver~\cite{chambolle2011} solves the total variation problem in~\eqref{eq:tv_objective} for the observation and for each of its $M$ perturbed copies.
Each label then contains random error from the finite number of probes and two systematic errors:
finite-difference error from the finite step $\pertTau$ in~\eqref{eq:mc_divergence}, and solver truncation bias from stopping the solver after a finite number of iterations.
We fix $\pertTau$ and set the iteration count from the resolution and the relative noise level.
On a set of calibration images, this iteration count keeps the sum of the two systematic errors below $0.30$ times the standard error of the probe average.
For the solver truncation bias, we use a known closed-form value at large $\regParam$.
Appendix~\ref{sec:appendix_truncation} derives the truncation error, and Appendix~\ref{sec:appendix_calibration} details the calibration.

\paragraph{Training protocol.}
We optimize the network parameters by minimizing soft binary cross-entropy,
\begin{equation}\label{eq:bce_loss}
\mathcal{L}(r, r_{\bm{\theta}}) = - r \log r_{\bm{\theta}} - (1 - r) \log (1 - r_{\bm{\theta}}),
\end{equation}
whose gradient does not vanish as $r_{\bm{\theta}} \to 0$ or $r_{\bm{\theta}} \to 1$, unlike that of a squared-error loss.
We train for $250$ epochs using AdamW~\cite{loshchilov2019} with initial learning rate $\ensuremath{10^{-3}}$, weight decay $\ensuremath{1\times 10^{-4}}$, a cosine annealing schedule, and batch size $16$.
The reserved validation split is used to select the checkpoint with the lowest loss across all training epochs.

\paragraph{Model selection across seeds.}
We train three models with the same architecture and data, varying the random seed for weight initialization and batch order.
We rank them by GDF prediction error on a separate validation parity suite and use the median model for all experiments (Appendix~\ref{sec:appendix_validation}).

\section{Experiments and Results}\label{sec:experiments}
We evaluate the surrogate across three benchmarks:
(i) prediction parity on held-out test configurations;
(ii) continuous regularization sweeps and parameter selection under SURE and MDP; and
(iii) zero-shot transfer (of i and ii) to unseen spatial resolutions ($128 \times 128$ and $224 \times 224$ pixels).
All three tests draw clean images only from the held-out test splits.
Prediction accuracy is measured by the coefficient of determination $R^2$ and the mean absolute error $\MAE$ between the surrogate and the Monte Carlo reference values of the normalized label $r = \GDF / \dimN$.
For parameter selection, we apply SURE~\eqref{eq:sure_risk} and MDP~\eqref{eq:mdp_criterion} to the surrogate and the reference GDF, and count the sweeps where both select the same candidate.
When the selections differ, we evaluate both candidates under the reference criterion.
The criterion excess is the amount by which the surrogate selection is worse, in SURE risk or in absolute MDP deviation from unity.
We express this excess in units of its propagated standard error $\SE$ (Appendix~\ref{sec:appendix_selection_uncertainty}).
Table~\ref{tab:main_summary} summarizes the quantitative results across all experiments.
The synthetic noise level is treated as unknown and is only used to generate the observations.
In all experiments below, $\noiseSigma$ is the wavelet estimate (Appendix~\ref{sec:appendix_selection_uncertainty}).

\begin{figure}
\includegraphics{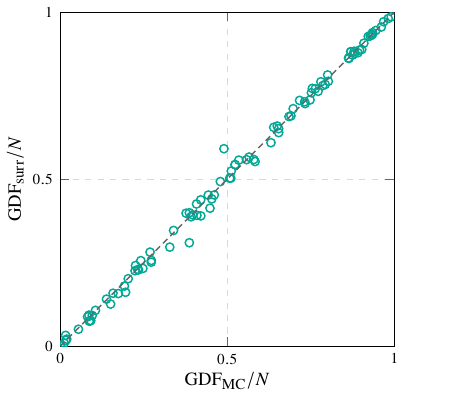}
\caption{\textbf{In-distribution parity evaluation.} Surrogate predictions ($\surrGDF / \dimN$) versus Monte Carlo reference evaluations ($\mcGDF / \dimN$) across 100~held-out clinical configurations on $64 \times 64$ images ($R^2 = 0.996$, $\MAE = 0.012$).}
\label{fig:parity}

\end{figure}

\paragraph{Parity on held-out data.}
We draw distinct clean images from the held-out test splits, choosing among the four modalities with equal probability.
For each image, we sample the relative noise level $\eta = \noiseSigma / \std(\cleanX)$ uniformly from $[0.05, 1.0]$ and add Gaussian noise.
To avoid concentrating parity samples near the flat ends of the GDF curve, we draw $\regParam$ such that $\log_{10}\regParam \sim \operatorname{Logistic}(-1.5206, 0.8435/\ln 10)$, truncated to its $[0.01, 0.99]$ quantiles.
The two logistic parameters come from one least-squares sigmoid fit to pooled Monte Carlo GDF regularization sweeps on validation images from all four modalities, each at a different noise level in $[0.05, 1.0]$.
This gives approximately uniform coverage across the held-out parity suite.
Figure~\ref{fig:parity} shows the parity scatter plot ($\surrGDF / \dimN$ versus $\mcGDF / \dimN$) across $100$ held-out test configurations at $64 \times 64$ pixels.
The surrogate achieves $R^2 = 0.996$ and $\MAE = 0.012$.
By~\eqref{eq:sure_risk}, an error $\Delta r$ in the predicted label shifts the SURE estimate by $2\noiseSigma^2 \Delta r$.
So, the surrogate error shifts SURE by $\fpeval{round(2*0.012,3)}\,\noiseSigma^2$ in mean absolute value.

\begin{figure*}[t]
\includegraphics{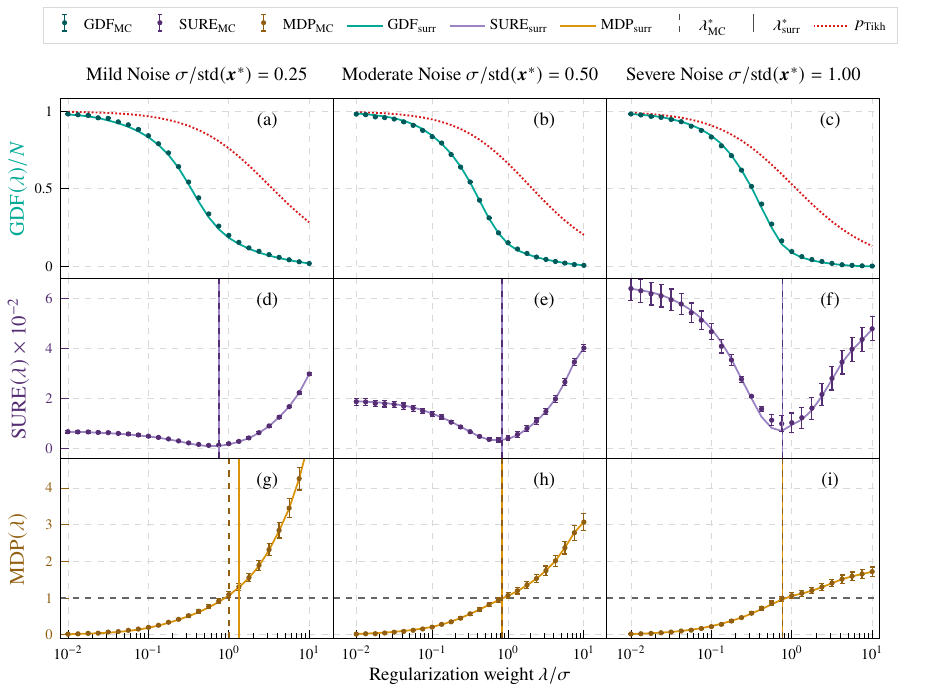}
\caption{\textbf{GDF and parameter selection for abdominal CT (LiTS) at $64 \times 64$ pixels.}
Columns show mild, moderate, and severe noise.
Rows show normalized GDF with the dotted Tikhonov anchor (a--c), SURE (d--f), and MDP (g--i).
Markers show Monte Carlo estimates ($M = 60$) with $\pm 1$ SE error bars.
Solid curves show surrogate predictions.
Both criteria use wavelet MAD noise estimates, whose uncertainty is shared across the sweep.
Dashed and solid vertical lines mark Monte Carlo and surrogate parameter selections, respectively.
The horizontal dashed line marks the MDP target of unity.
Appendix~\ref{sec:appendix_sweeps} shows the remaining modalities and resolutions.}
\label{fig:sweeps}

\end{figure*}

\paragraph{Regularization sweeps and parameter selection.}
We next evaluate GDF prediction and parameter selection across regularization sweeps at $64 \times 64$ pixels.
We fix one held-out test image per clinical modality and corrupt each image at three noise tiers, $\noiseSigma / \std(\cleanX) \in \{0.25, 0.50, 1.00\}$, which gives $12$ test sweeps.
Each sweep evaluates $25$ candidate regularization parameters, logarithmically spaced over $\regParam / \noiseSigma \in [10^{-2}, 10]$.
Scaling by $\noiseSigma$ roughly aligns the regularization transition across sweeps, and the range covers the transition onset, the typical SURE minimum, and the low-capacity floor for all test sweeps.
Across these sweeps, the surrogate achieves a mean $R^2 = 1.000$ and a mean $\MAE = 0.0055$.
Figure~\ref{fig:sweeps} shows representative abdominal CT trajectories.
The surrogate and reference selections match in $7/12$ SURE cases and $10/12$ MDP cases.
For the differing selections, the median (maximum) excess is $1.28\,\SE$ ($1.71\,\SE$) for SURE and $0.118\,\SE$ ($0.159\,\SE$) for MDP.
Table~\ref{tab:main_summary} reports prediction accuracy and criterion excess by modality and noise level.
Appendix~\ref{sec:appendix_sweeps} shows the full sweeps and TV reconstructions at the selected parameters for all modalities and noise levels.

\begin{figure}
\includegraphics{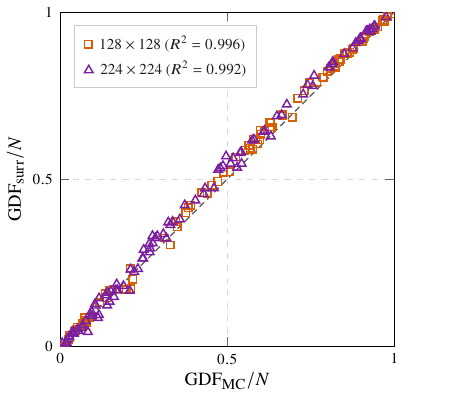}
\caption{\textbf{Zero-shot prediction parity at unseen resolutions.}
Surrogate predictions ($\surrGDF / \dimN$) versus Monte Carlo reference evaluations ($\mcGDF / \dimN$) under total variation denoising at unseen grid resolutions $128 \times 128$ ($R^2 = 0.996$, $\MAE = 0.018$) and $224 \times 224$ ($R^2 = 0.992$, $\MAE = 0.023$).}
\label{fig:scale_parity}

\end{figure}

\paragraph{Zero-shot scale generalization.}
We evaluate the surrogate, trained exclusively on $64 \times 64$ images, at $128 \times 128$ and $224 \times 224$ pixels.\footnote{BloodMNIST images at $224 \times 224$ pixels are upsampled from $200 \times 200$ source crops, all others are downsampled or at native resolution (Appendix~\ref{sec:appendix_data}).}
We use two tests: prediction parity on sampled configurations and regularization sweeps across the same modality and noise-tier combinations.
The test data are generated as in the corresponding in-distribution tests, with only the image resolution changed.
On the multi-scale parity benchmark (Figure~\ref{fig:scale_parity}), the network achieves $R^2 = 0.996$ ($\MAE = 0.018$) at $128 \times 128$ pixels and $R^2 = 0.992$ ($\MAE = 0.023$) at $224 \times 224$ pixels.
This MAE is $\fpeval{round(0.018/0.012,1)}$ and $\fpeval{round(0.023/0.012,1)}$ times the in-distribution value.
Across the $12$ sweeps, the mean prediction accuracy is $R^2 = 0.999$ ($\MAE = 0.011$) at $128 \times 128$ pixels and $R^2 = 0.997$ ($\MAE = 0.015$) at $224 \times 224$ pixels.
This mean MAE is $\fpeval{round(0.011/0.0055,1)}$ and $\fpeval{round(0.015/0.0055,1)}$ times the in-distribution value.
The surrogate and Monte Carlo selections match in $9/12$ SURE cases and $12/12$ MDP cases at $128 \times 128$ pixels.
At $224 \times 224$ pixels, the corresponding counts are $7/12$ and $10/12$, against $7/12$ and $10/12$ at $64 \times 64$ pixels.
Across the differing selections at both unseen resolutions, the median (maximum) excess is $1.26\,\SE$ ($2.69\,\SE$) for SURE and $0.265\,\SE$ ($0.383\,\SE$) for MDP.
Table~\ref{tab:main_summary} reports prediction accuracy and criterion excess by modality, noise level, and resolution.

\afterpage{\afterpage{%
\begin{table*}[p]
\begingroup
\setlength{\tabcolsep}{3.0pt}
\setlength{\belowcaptionskip}{6pt}
\caption{Prediction accuracy and criterion excess across modalities, noise, and resolutions.
$R^2$ and $\MAE$ compare predicted and reference $\GDF/\dimN$.
Excess is the Monte Carlo objective at the surrogate-selected candidate minus its value at the reference-selected candidate, in units of its propagated standard error (SE), for SURE risk and absolute MDP deviation from unity.
Summary rows give the median and maximum excess among differing selections and exact candidate match counts (Appendix~\ref{sec:appendix_selection_uncertainty}). The surrogate was trained only at $64 \times 64$ pixels.}
\label{tab:main_summary}
\begin{tabularx}{\linewidth}{lc*{6}{>{\centering\arraybackslash}X}}
\toprule
& $\noiseSigma / \std(\cleanX)$ & \multicolumn{2}{c}{$64 \times 64$} & \multicolumn{2}{c}{$128 \times 128$} & \multicolumn{2}{c}{$224 \times 224$} \\
\midrule
& & $R^2$ & $\MAE$ & $R^2$ & $\MAE$ & $R^2$ & $\MAE$ \\
\cmidrule(lr){3-8}
\addlinespace[6pt]
\multicolumn{8}{l}{\textbf{\textit{Prediction Parity}}} \\
\addlinespace
Abdominal CT & [0.07, 0.99] & 0.998 & 0.0087 & 0.996 & 0.017 & 0.991 & 0.026 \\
Colon Pathology & [0.06, 0.92] & 0.995 & 0.014 & 0.995 & 0.018 & 0.991 & 0.02 \\
Chest X-Ray & [0.05, 0.99] & 0.994 & 0.013 & 0.996 & 0.017 & 0.983 & 0.019 \\
Blood Cell Microscopy & [0.09, 0.95] & 0.998 & 0.01 & 0.995 & 0.02 & 0.991 & 0.027 \\
\addlinespace
Overall & [0.05, 0.99] & 0.996 & 0.012 & 0.996 & 0.018 & 0.992 & 0.023 \\
\addlinespace[6pt]
\multicolumn{8}{l}{\textbf{\textit{Regularization Sweeps}}} \\
\addlinespace
Abdominal CT & 0.25 & 0.999 & 0.0093 & 0.999 & 0.011 & 0.995 & 0.021 \\
& 0.50 & 1.000 & 0.0044 & 0.999 & 0.011 & 0.998 & 0.014 \\
& 1.00 & 0.999 & 0.0063 & 0.999 & 0.0095 & 0.999 & 0.011 \\
Colon Pathology & 0.25 & 1.000 & 0.0032 & 0.999 & 0.0099 & 0.999 & 0.0093 \\
& 0.50 & 0.999 & 0.0098 & 1.000 & 0.0068 & 0.998 & 0.014 \\
& 1.00 & 1.000 & 0.0027 & 0.999 & 0.01 & 0.997 & 0.017 \\
Chest X-Ray & 0.25 & 1.000 & 0.0057 & 0.998 & 0.015 & 0.997 & 0.018 \\
& 0.50 & 0.999 & 0.0055 & 0.999 & 0.011 & 0.998 & 0.014 \\
& 1.00 & 1.000 & 0.0032 & 1.000 & 0.0074 & 0.998 & 0.014 \\
Blood Cell Microscopy & 0.25 & 1.000 & 0.0047 & 0.999 & 0.011 & 0.997 & 0.016 \\
& 0.50 & 0.999 & 0.0061 & 0.999 & 0.013 & 0.997 & 0.018 \\
& 1.00 & 1.000 & 0.0053 & 0.998 & 0.013 & 0.997 & 0.014 \\
\addlinespace
Mean (sweeps) & & 1.000 & 0.0055 & 0.999 & 0.011 & 0.997 & 0.015 \\
\addlinespace
\multicolumn{2}{l}{} & \multicolumn{6}{c}{Excess [SE]} \\
\cmidrule(lr){3-8}
& & SURE & MDP & SURE & MDP & SURE & MDP \\
\addlinespace[6pt]
\multicolumn{8}{l}{\textbf{\textit{Parameter Selection}}} \\
\addlinespace
Abdominal CT & 0.25 & 0 & 0.159 & 0 & 0 & 0 & 0 \\
 & 0.50 & 0 & 0 & 0 & 0 & 0 & 0.146 \\
 & 1.00 & 0 & 0 & 0 & 0 & 0 & 0 \\
Colon Pathology & 0.25 & 0.289 & 0 & 0 & 0 & 1.24 & 0 \\
 & 0.50 & 1.29 & 0 & 0.583 & 0 & 0 & 0 \\
 & 1.00 & 0 & 0 & 0 & 0 & 0 & 0 \\
Chest X-Ray & 0.25 & 0 & 0 & 0.478 & 0 & 2.69 & 0.383 \\
 & 0.50 & 0 & 0 & 0 & 0 & 2.22 & 0 \\
 & 1.00 & 0 & 0.0762 & 0 & 0 & 1.28 & 0 \\
Blood Cell Microscopy & 0.25 & 1.28 & 0 & 0 & 0 & 0 & 0 \\
 & 0.50 & 1.71 & 0 & 0 & 0 & 0 & 0 \\
 & 1.00 & 1.24 & 0 & 0.975 & 0 & 1.44 & 0 \\
\addlinespace
\multicolumn{2}{l}{Median (of non-zero)} & 1.28 & 0.118 & 0.583 & \expMissingValue & 1.44 & 0.265 \\
\multicolumn{2}{l}{Maximum} & 1.71 & 0.159 & 0.975 & \expMissingValue & 2.69 & 0.383 \\
\addlinespace
\multicolumn{2}{l}{Matches (zeros)} & $7/12$ & $10/12$ & $9/12$ & $12/12$ & $7/12$ & $10/12$ \\
\bottomrule
\end{tabularx}
\endgroup

\end{table*}
}}

\section{Discussion and Conclusion}\label{sec:discussion}\label{sec:conclusion}
We evaluated the predicted GDF at two levels: its agreement with the Monte Carlo reference, and the SURE and MDP selections that it produces.
On the held-out parity suite at the training resolution ($64 \times 64$ pixels), predicted GDF values agree with the reference ($R^2 = 0.996$, $\MAE = 0.012$).
On regularization sweeps at the same resolution, the surrogate tracks the reference trajectories (mean $R^2 = 1.000$, $\MAE = 0.0055$) and selects the same candidate in most cases ($7/12$ SURE and $10/12$ MDP cases).
But, when the selections differ, the sweep $R^2$ does not measure the resulting selection error.
That error depends on the curvature of SURE near its minimum, or the slope of MDP at the unity-crossing.
We therefore report disagreements as an excess in SURE risk or in absolute MDP deviation, scaled by its propagated standard error.
On this scale the disagreements are small: the median (maximum) excess among differing selections is $1.28\,\SE$ ($1.71\,\SE$) for SURE and $0.118\,\SE$ ($0.159\,\SE$) for MDP.
The predicted degrees of freedom therefore support the same (or virtually identical) SURE and MDP decisions as the Monte Carlo reference.

The resolution experiments extend the same tests to unseen image resolutions.
Without retraining, parity accuracy is $R^2 = 0.996$ ($\MAE = 0.018$) at $128 \times 128$ pixels and $R^2 = 0.992$ ($\MAE = 0.023$) at $224 \times 224$ pixels.
The sweeps retain mean accuracies of $R^2 = 0.999$ ($\MAE = 0.011$) at $128 \times 128$ pixels and $R^2 = 0.997$ ($\MAE = 0.015$) at $224 \times 224$ pixels.
Parameter selections agree with the reference in $16/24$ SURE cases and $22/24$ MDP cases across unseen resolutions.
Where the selections differ, the excess reaches at most $2.69\,\SE$ for SURE ($224 \times 224$ pixels) and $0.383\,\SE$ for MDP ($224 \times 224$ pixels).
With this architecture, training at a single image size suffices across all three tested resolutions.

The surrogate differs in kind from learned reconstruction and from learned parameter regression.
In learned reconstruction, a network replaces the estimator, so the reconstruction is a learned map rather than the minimizer of a stated convex objective~\cite{zhang2017,gilton2021,ongie2020}.
Networks trained to reconstruct the SURE minimizer directly fix one noise model and one risk criterion during training~\cite{soltanayev2018}.
Learned parameter regression keeps the solver, like our method, but it fixes one supervised loss and tunes the weight against it, as in bilevel optimization~\cite{kunisch2013} and trained regressors~\cite{afkham2021}.
Our network predicts neither pixels nor a weight.
It takes the fixed estimator as given and predicts its generalized degrees of freedom, so every reported reconstruction is the exact minimizer of the convex problem in~\eqref{eq:tv_objective}.
A learned reconstruction could also supply a cheap estimate of its degrees of freedom, but that describes the sensitivity of the learned map.
The surrogate prediction describes the estimator in~\eqref{eq:tv_objective}, so any criterion that takes $\GDF(\regParam)$ as input can use it unchanged.
A prediction error can shift the selected weight but cannot introduce structure that the solver would not produce, so the surrogate emulates the tuning procedure rather than replaces it.

That emulation also defines the scope of the result.
Our model covers isotropic TV denoising under additive white Gaussian noise with an identity forward operator and a single regularization parameter.
However, the same amortization principle extends to three broader settings where the divergence is expensive to evaluate.
First, linear inverse problems with non-identity forward operators, such as deconvolution, inpainting, or tomographic reconstruction, retain the coupled curvature matrix and large linear solve in the exact TV support formula~\cite{vaiter2017}.
Second, smoothed TV penalties such as Huber~\cite{huber1964} or Charbonnier~\cite{charbonnier1997} introduce a threshold parameter, which turns one-dimensional sweeps into two-dimensional parameter grids and multiplies the number of perturbed solves needed.
Third, black-box denoisers whose output is the result of an iterative optimization procedure often lack closed-form divergence expressions but can be handled by randomized Monte Carlo perturbation~\cite{ramani2008}.
Each setting keeps the same prediction target but changes the structure that the surrogate must capture.
Beyond image reconstruction, neural surrogates could potentially amortize GDF estimation for adaptive model search~\cite{tibshirani2015} and even deep neural-network training itself~\cite{gao2016}.

We have shown that the cost of GDF estimation for two-dimensional TV denoising can be paid offline once, and removed from the tuning loop.
At test time, a parameter search with the surrogate, such as a grid sweep or Brent's method~\cite{brent1973}, evaluates SURE or MDP at $S$ candidate weights.
This search requires only the $S$ reconstruction solves that the residual needs, instead of $S(M + 1)$ with the usual Monte Carlo method.
A criterion that uses the degrees of freedom alone, such as a target-GDF rule, needs only network evaluations to find the optimal parameter.
The predictions transfer across image resolutions without retraining, and the remaining selection differences are of the order of the reference standard error.
The generalization requires one condition: the estimator is trusted, and only its degrees of freedom are expensive to evaluate.
Under that condition, a learned predictor of the degrees of freedom suffices to tune the estimator at low cost.
That condition holds well beyond total variation, so the approach offers a route to fast, principled tuning for many estimators whose degrees of freedom are otherwise expensive to evaluate.

\section*{Data Availability}\label{sec:data_availability}
The source code, trained surrogate weights, generated datasets, and solver calibration files are openly available at \metadataPublicRepoLink.
We produced the results in this article from version \metadataPublicVersion.
The code and the model weights are released under the MIT license.
The generated datasets and the solver calibration files are released under the CC BY-SA 4.0 license.
The repository documents each step to regenerate the datasets, retrain the surrogate, and rerun the benchmarks.
The clean reference images come from third-party datasets, and we do not redistribute the source archives.
Instead, the repository includes the code that downloads the source data and builds our image archives from it.
The abdominal CT volumes are from LiTS~\cite{bilic2023liver}, distributed through the Medical Segmentation Decathlon under the CC BY-SA 4.0 license.
The colon pathology, chest X-ray, and blood cell microscopy images are from MedMNIST+~\cite{yang2023medmnist}, distributed under the CC BY 4.0 license.
Appendix~\ref{sec:appendix_data} describes how we derived the abdominal CT archives from the source volumes.

\clearpage
\bibliographystyle{unsrtnat}
\bibliography{references}

\clearpage
\appendix
\section{Clinical Dataset Preparation}\label{sec:appendix_data}
\paragraph{LiTS image extraction.}
MedMNIST+ derives CT images from the LiTS volumes~\cite{yang2023medmnist,bilic2023liver}, but it contains many small crops upsampled to the target size.
We therefore build new archives from the same source, using the LiTS abdominal CT volumes and liver segmentation masks.\footnote{We downloaded the volumes and masks from the MedOtter/msd-liver copy on Hugging Face: \url{https://huggingface.co/datasets/MedOtter/msd-liver}.}
Each volume is a three-dimensional stack of two-dimensional cross-sections, called axial slices.
For each axial slice that contains liver, we center a square crop of $1.05$ times the larger liver bounding-box side on the mask centroid.
Pixels at or below $-200$ Hounsfield units count as air, such as the background outside the body.
If more than $5\%$ of the crop is air, the crop is shifted horizontally by up to $30$ pixels to the position with the least air.
Slices whose crop still exceeds this air fraction are discarded.
Retained crops are then clipped to $[-160, 240]$ Hounsfield units and mapped linearly to 8-bit gray levels from 0 to 255, the storage format of the MedMNIST+ images.
The archives cover the image sizes $s \in \{64, 128, 224\}$ pixels, one size per archive.
A crop enters the size-$s$ archive as an $s \times s$ image, resized with Lanczos interpolation, only if the larger side of its liver bounding box is at least $s$ pixels, so no CT image is upsampled.

\paragraph{LiTS splits.}
We assign each volume to exactly one of the training, validation, and test splits, so that images from one volume never appear in two splits.
A volume keeps its assigned split at all three image sizes.
Only volumes with larger livers contribute images to the $128 \times 128$ and $224 \times 224$ archives, and a purely random assignment could give the validation or test split few or none of these volumes.
We therefore balance the assignment by liver size.
We label a volume large if it meets the common minimum slice count in the $224 \times 224$ archive, medium if it meets this count in the $128 \times 128$ archive only, and small otherwise.
The $5$ of $131$ volumes that fall below the same minimum in the $64 \times 64$ archive are excluded.
Among the large, the medium, and the small volumes separately, a fixed-seed permutation assigns the volumes to the three splits in proportions of $71\%$, $10\%$, and $20\%$.
Table~\ref{tab:lits_splits} lists the resulting volume and image counts.

\paragraph{MedMNIST modalities.}
Colon pathology (PathMNIST), chest X-ray (ChestMNIST), and blood cell microscopy (BloodMNIST) images are drawn from the MedMNIST+ release of MedMNIST v2~\cite{yang2023medmnist} at $64 \times 64$, $128 \times 128$, and $224 \times 224$ pixels.
MedMNIST+ resizes the source images to these sizes.
PathMNIST at $224 \times 224$ pixels uses the source images directly.
BloodMNIST images are center-cropped to $200 \times 200$ pixels before resizing, so the $224 \times 224$ BloodMNIST images are upsampled; all other images are downsampled.
We use the released training, validation, and test splits without modification.

\begin{table}[h]
\centering
\caption{LiTS volumes and images per split and image size.
The volume count includes every CT volume with at least one image at that size.
Images are the liver-centered crops of axial slices, resized to the column's image size.
Each volume keeps its split at every size, so the volumes and slices at a larger size are a subset of those at each smaller size.}
\label{tab:lits_splits}
\setlength{\tabcolsep}{3.0pt}
\begin{tabularx}{\linewidth}{lXccc}
\toprule
& Split & $64 \times 64$ & $128 \times 128$ & $224 \times 224$ \\
\midrule
Volumes & Training & 89 & 87 & 58 \\
& Validation & 12 & 12 & 8 \\
& Test & 25 & 24 & 19 \\
\midrule
Images & Training & 5688 & 4173 & 1616 \\
& Validation & 792 & 625 & 255 \\
& Test & 2357 & 1810 & 876 \\
\bottomrule
\end{tabularx}

\end{table}

\clearpage

\section{Solver Truncation Error in the Flat Region}\label{sec:appendix_truncation}

A Monte Carlo label is computed by a solver that stops after $K$ iterations, so it reports the sensitivity of the $K$-step map $\obsY \mapsto \estX_K(\obsY)$ and not that of the estimator $\estX(\obsY)$ that minimizes~\eqref{eq:tv_objective}.
This appendix shows how we compute that truncation error for a sufficiently large regularization parameter.
The Jacobian of the $K$-step map is $\bm{H}_K = \partial \estX_K / \partial \obsY$, and the label reports the normalized capacity $r_K = \Tr(\bm{H}_K)/\dimN$.
The corresponding quantity for the estimator is $r = \Tr(\partial \estX / \partial \obsY)/\dimN$~\cite{ye1998,efron2004}.
The truncation error is the difference $E_K = r_K - r$.

\paragraph{The estimator collapses to the mean image.}
For sufficiently large $\regParam$, the estimator of~\eqref{eq:tv_objective} is the mean image $\bar{\obsY}$, and does not depend on $\regParam$.
To see this, we write the total variation in its dual form $\tvnorm{\bm{x}} = \sup\{\langle \nabla \bm{x}, \bm{p} \rangle : \norm{\bm{p}_i}_2 \le 1\}$, where the supremum runs over vector fields $\bm{p}$ with one entry $\bm{p}_i \in \mathbb{R}^2$ per pixel.
The gradient of the mean image is zero, so every admissible field attains the supremum, and the subdifferential there is $\partial \tvnorm{\bar{\obsY}} = \{\nabla^{\top} \bm{p} : \norm{\bm{p}_i}_2 \le 1\}$.
By the optimality condition $\obsY - \bar{\obsY} \in \regParam\, \partial \tvnorm{\bar{\obsY}}$, the mean image is the minimizer exactly when $\obsY - \bar{\obsY} = \nabla^{\top} \bm{p}$ for some field with $\norm{\bm{p}_i}_2 \le \regParam$.
The residual $\obsY - \bar{\obsY}$ sums to zero and $\nabla^{\top}$ maps onto the zero-sum vectors, so some field $\bm{p}$ satisfies $\nabla^{\top} \bm{p} = \obsY - \bar{\obsY}$.
Hence the mean image is the minimizer exactly for $\regParam \ge \regParam_c(\obsY) = \min\{\max_i \norm{\bm{p}_i}_2 : \nabla^{\top} \bm{p} = \obsY - \bar{\obsY}\}$, which is finite.
The value $\regParam_c(\obsY)$ is a norm of the residual, so it is continuous in $\obsY$.
Hence, for $\regParam > \regParam_c(\obsY)$, the inequality $\regParam > \regParam_c$ also holds on a neighborhood of $\obsY$.
On this neighborhood the estimator maps each observation to its mean image.
The Jacobian of this map is the $\dimN \times \dimN$ matrix with every entry $1/\dimN$.
Its trace is $1$, so $r = 1/\dimN$.
Hence, for $\regParam > \regParam_c$, the truncation error is $E_K = r_K - 1/\dimN$.

\paragraph{The Chambolle--Pock iteration.}
For denoising, each iteration of the Chambolle--Pock method~\cite{chambolle2011} for~\eqref{eq:tv_objective} performs, in order, the updates
\begin{equation}\label{eq:appendix_cp}
\begin{aligned}
\bm{u} &\leftarrow \frac{\bm{u} + \sigma_{\mathrm{cp}}(\bm{z} - \obsY)}{1 + \sigma_{\mathrm{cp}}}, \\
\bm{p} &\leftarrow \operatorname{Proj}_{\regParam}\bigl(\bm{p} + \sigma_{\mathrm{cp}} \nabla \bm{z}\bigr), \\
\bm{x} &\leftarrow \bm{x} - \tau_{\mathrm{cp}}\bigl(\bm{u} + \nabla^{\top} \bm{p}\bigr), \\
\bm{z} &\leftarrow \bm{x} + \theta(\bm{x} - \bm{x}_{\mathrm{prev}}).
\end{aligned}
\end{equation}
Here $\bm{u}$ and $\bm{p}$ are the dual variables of the data term and of the total variation, and $\bm{x}_{\mathrm{prev}}$ is the value of $\bm{x}$ before its update.
The projection $\operatorname{Proj}_{\regParam}$ maps each entry $\bm{p}_i$ to the nearest point of the disk of radius $\regParam$.
The constants are the primal step $\tau_{\mathrm{cp}} = 0.31$, the dual step $\sigma_{\mathrm{cp}} = 0.31$, and the relaxation $\theta = 1.0$.
The iteration starts from $\bm{x} = \bm{z} = \obsY$ and $\bm{u} = \bm{p} = \bm{0}$.

\paragraph{Linearity of the solver map.}
For large $\regParam$, the $K$-step map is linear in the observation and does not depend on $\regParam$.
The projection is the only nonlinear step in~\eqref{eq:appendix_cp}: every other update is jointly linear in the state and the observation.
When the projection changes nothing, the dual update becomes $\bm{p} \leftarrow \bm{p} + \sigma_{\mathrm{cp}} \nabla \bm{z}$, and we call the resulting iteration the unprojected recursion.
Its updates and start are linear in $\obsY$, so its dual fields $\tilde{\bm{p}}^k$ after $k = 1, \ldots, K$ iterations are also linear in $\obsY$.
The projection never changes its input when $\regParam$ is at least $\regParamFlat = \max_{k \le K} \max_i \norm{\tilde{\bm{p}}^k_i}_2$, the largest pointwise norm of the unprojected dual fields.
The threshold depends on $K$, because the maximum runs over the first $K$ unprojected dual fields.
As a maximum of finitely many norms of linear functions of $\obsY$, the threshold $\regParamFlat$ is finite and continuous in $\obsY$.
For $\regParam > \regParamFlat(\obsY, K)$, the same holds at nearby observations, so the $K$-step map equals the unprojected recursion on a neighborhood of $\obsY$.
In this regime, the Jacobian $\bm{H}_K$ of the $K$-step map is therefore the matrix of the unprojected recursion, a fixed matrix that contains no $\regParam$.

\paragraph{The trace as a sum of mode gains.}
For $\regParam > \regParamFlat$, the trace of $\bm{H}_K$ is a sum of scalar gains, one per cosine mode, each computed by a four-variable recursion.
Let $\opL = \nabla^{\top} \nabla \in \mathbb{R}^{\dimN \times \dimN}$ be the Neumann Laplacian on the square grid of $\dimN$ pixels.
The orthonormal two-dimensional discrete cosine basis $\{\bm{\phi}_{j,m}\}$ diagonalizes $\opL$~\cite{strang1999}, with eigenvalues
\begin{equation}\label{eq:appendix_laplacian_eigenvalues}
\mu_{j,m} = \Bigl(2 - 2\cos\frac{\pi j}{\sqrt{\dimN}}\Bigr) + \Bigl(2 - 2\cos\frac{\pi m}{\sqrt{\dimN}}\Bigr), \qquad j, m = 0, \ldots, \sqrt{\dimN}-1.
\end{equation}
Only the constant mode $(j,m) = (0,0)$ has eigenvalue zero.
We write $\bm{q} = \nabla^{\top} \bm{p}$, so that the unprojected dual update becomes $\bm{q} \leftarrow \bm{q} + \sigma_{\mathrm{cp}} \opL \bm{z}$.
Since the primal update uses $\bm{p}$ only through $\bm{q}$, every update of $(\bm{u}, \bm{q}, \bm{x}, \bm{z})$ multiplies these variables only by scalars and by $\opL$.
For $\regParam > \regParamFlat$, composing $K$ such updates gives $\bm{H}_K = g_K(\opL)$ for a polynomial $g_K$.
Each mode is therefore only scaled, $\bm{H}_K \bm{\phi}_{j,m} = g_K(\mu_{j,m}) \bm{\phi}_{j,m}$, and we call the factor $g_K(\mu_{j,m})$ the gain of mode $(j,m)$.
To compute a gain, we run the unprojected recursion on the mode $\bm{\phi}_{j,m}$ as observation and read off the coefficient of $\bm{\phi}_{j,m}$ in its output $\bm{x}$.
The coefficients then obey the scalar recursion
\begin{equation}\label{eq:solver_mode_recursion}
\begin{aligned}
u &\leftarrow \frac{u + \sigma_{\mathrm{cp}}(z - 1)}{1 + \sigma_{\mathrm{cp}}}, \\
q &\leftarrow q + \sigma_{\mathrm{cp}} \mu z, \\
x &\leftarrow x - \tau_{\mathrm{cp}}(u + q), \\
z &\leftarrow x + \theta(x - x_{\mathrm{prev}}),
\end{aligned}
\end{equation}
with $\mu = \mu_{j,m}$, started at $x = z = 1$ and $u = q = 0$.
The gain $g_K(\mu)$ is the value of $x$ after $K$ steps.
For $\mu = 0$, this start is a fixed point of~\eqref{eq:solver_mode_recursion}, so $g_K(0) = 1$ for every $K$.
The trace of $\bm{H}_K$ is the sum of its eigenvalues, so $\Tr(\bm{H}_K) = \sum_{j,m} g_K(\mu_{j,m})$.
For $\regParam > \max(\regParam_c, \regParamFlat)$, the constant mode cancels the $1/\dimN$ in $E_K = r_K - 1/\dimN$, which leaves
\begin{equation}\label{eq:appendix_truncation}
E_K = \frac{1}{\dimN} \sum_{(j,m) \neq (0,0)} g_K(\mu_{j,m}).
\end{equation}
The step constants are fixed and the eigenvalues depend only on $\dimN$, so $E_K$ depends only on $K$ and $\dimN$.
The range of $\regParam$ where this value holds depends also on $\obsY$ and $K$.

\paragraph{The gains in closed form.}
For completeness, we also state the gains and the truncation error in closed form.
The scalar recursion~\eqref{eq:solver_mode_recursion} is affine in the state $\bm{s} = (u, q, x, z)^{\top}$.
Its fixed point $\bm{s}^* = (-1, 1, 0, 0)^{\top}$ does not depend on $\mu$, so each step maps the deviation $\bm{s} - \bm{s}^*$ to $\bm{G}(\mu)(\bm{s} - \bm{s}^*)$, with
\begin{equation}\label{eq:appendix_mode_matrix}
\bm{G}(\mu) =
\begin{pmatrix}
b & 0 & 0 & \sigma_{\mathrm{cp}} b \\
0 & 1 & 0 & \sigma_{\mathrm{cp}} \mu \\
-\tau_{\mathrm{cp}} b & -\tau_{\mathrm{cp}} & 1 & -\tau_{\mathrm{cp}} \sigma_{\mathrm{cp}} (b + \mu) \\
-(1+\theta) \tau_{\mathrm{cp}} b & -(1+\theta) \tau_{\mathrm{cp}} & 1 & -(1+\theta) \tau_{\mathrm{cp}} \sigma_{\mathrm{cp}} (b + \mu)
\end{pmatrix},
\end{equation}
where $b = 1/(1 + \sigma_{\mathrm{cp}})$.
The start $x = z = 1$ and $u = q = 0$ gives the initial deviation $\bm{v} = (1, -1, 1, 1)^{\top}$, and the fixed point has $x = 0$.
Hence the gain is the third entry of $\bm{G}(\mu)^K \bm{v}$, and~\eqref{eq:appendix_truncation} becomes
\begin{equation}\label{eq:appendix_truncation_closed}
g_K(\mu) = \bigl[\bm{G}(\mu)^K \bm{v}\bigr]_3,
\qquad
E_K = \frac{1}{\dimN} \sum_{(j,m) \neq (0,0)} \bigl[\bm{G}(\mu_{j,m})^K \bm{v}\bigr]_3.
\end{equation}
Our code computes the gains by running the recursion~\eqref{eq:solver_mode_recursion} for $K$ steps.
It does not use the closed form~\eqref{eq:appendix_truncation_closed}.

\clearpage

\section{Solver Calibration for Monte Carlo Reference Labels}\label{sec:appendix_calibration}
All reference labels $\mcGDF(\regParam)$ use the randomized Monte Carlo estimator in~\eqref{eq:mc_divergence} with the Chambolle--Pock solver~\cite{chambolle2011}, so each value carries probe variance from the $M$ random probes, finite-difference error from $\pertTau$, and truncation error from finite iteration.
The label computation parameters $M$, $\pertTau$, and $K$ are therefore calibrated in advance so that these three errors stay controlled.
The calibration is performed over a set of $216$ configurations: $72$ clean validation images ($\fpeval{72/3}$ per resolution) crossed with the three noise tiers $\eta = \noiseSigma/\std(\cleanX) \in \{0.05, 0.50, 1.00\}$, spanning the four clinical modalities.
We target $E_K + |E_\tau| \le 0.30 \, \SE[\mcGDF/\dimN]$ per configuration, where $E_K$ is the truncation error of a label, $E_\tau$ its finite-difference error, and $\SE[\mcGDF/\dimN]$ the probe standard error of its per-pixel value.
This target keeps the deterministic bias small relative to Monte Carlo noise.
The reference uncertainty is then taken to be just $\SE[\mcGDF/\dimN]$.

\paragraph{Probe allocation.}
Each normalized label $\mcGDF(\regParam)/\dimN$ is the mean of $M$ per-probe divergences, with sample standard deviation $s$ and standard error $\SE[\mcGDF(\regParam)/\dimN] = s/\sqrt{M}$.
Because each probe averages over $\dimN$ pixels, $s$ scales roughly as $1/\sqrt{\dimN}$, so holding $M\dimN$ near constant equalizes the standard error across resolutions.
At the largest grid ($224 \times 224$ pixels), we fix $M = 5$, the smallest count leaving four degrees of freedom for the variance estimate, which sets $M = 15$ at $128 \times 128$ and $M = 60$ at $64 \times 64$.
The relative standard deviation $1/\sqrt{2(M-1)}$ of $s$ is then $9\%$, $19\%$, and $35\%$ at $64$, $128$, and $224$ pixels.

\paragraph{Finite-difference step.}
By Stein's identity~\cite{stein1981}, the secant estimator in~\eqref{eq:mc_divergence} is unbiased for the divergence averaged over a Gaussian neighborhood of $\obsY$ of scale $\pertTau$, so its finite-step bias vanishes as $\pertTau \to 0$.
In single-precision arithmetic, however, rounding error in the difference grows as $1/\pertTau$ as $\pertTau$ shrinks.
We set $\pertTau = \ensuremath{1\times 10^{-5}}$, close to where finite-step error and rounding error balance.
During calibration, we measure $E_\tau$ directly by running the single-precision solve at $\pertTau$ in lockstep with a double-precision CPU solve at step size $\ensuremath{1\times 10^{-8}}$ on the same observation and probes.
At each checkpoint $K$, the probe mean of their difference cancels probe variance and truncation error, isolating $E_\tau$.

\paragraph{Iteration budget.}
We take the flat-region truncation error $E_K$ of Appendix~\ref{sec:appendix_truncation} as an image-independent proxy at every $\regParam$.
For each calibration configuration, we advance the paired solves in increments of $50$ iterations using $60$ probes at every resolution to reduce sampling noise in $s$ and $E_\tau$.
At each checkpoint $K$, we test $E_K + |E_\tau| \le 0.30 \, s/\sqrt{M}$ with the production probe count $M$, and record the first passing checkpoint as $K^*$.
All $216$ configurations met this bound, with $K^*$ between $600$ and $3200$ iterations and $|E_\tau| \le 0.080\,\SE[\mcGDF/\dimN]$ at $K^*$.
In production, we use a fixed schedule $K(L, \eta)$ of grid side length $L = \sqrt{\dimN}$ and relative noise level $\eta$, anchored at the largest $K^*$ over the calibration images at each resolution and tier.
For $\eta = 0.05/0.50/1.00$, these anchors are $1150/1550/2100$ at $64 \times 64$ pixels, $1200/2100/3000$ at $128 \times 128$, and $1300/2550/3200$ at $224 \times 224$.
Between tiers, $K(L, \eta)$ interpolates linearly in $\log \eta$ and rounds up to a multiple of $50$.
Holding out each calibration image in turn and recomputing the tier maxima covers $209$ of the $216$ configurations.
Two limitations remain: $E_K$ is a flat-region proxy away from large $\regParam$, and the tier maxima give empirical calibration coverage rather than a formal bound on unseen images.

\clearpage

\section{Model Selection Across Training Seeds}\label{sec:appendix_validation}
\begin{figure}[!htbp]
\includegraphics{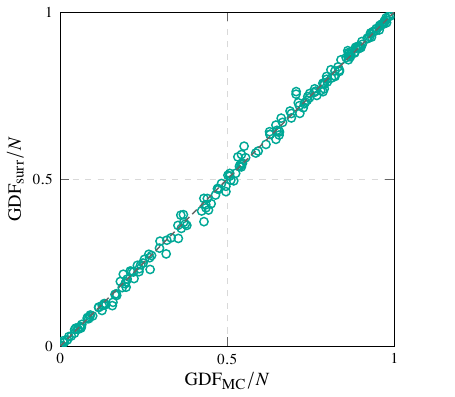}
\caption{\textbf{Validation parity evaluation for the selected median model.}
Surrogate predictions ($\surrGDF / \dimN$) versus Monte Carlo reference evaluations ($\mcGDF / \dimN$) across 200{} held-out stochastic validation configurations ($64 \times 64$ pixels) spanning all four clinical modalities and noise levels ($R^2 = 0.998$, $\MAE = 0.0098$).
Dashed red line denotes the identity diagonal.}
\label{fig:val_parity}

\end{figure}

We trained three models with identical architecture, data, and hyperparameters using pre-specified seeds.
All three models were evaluated on the same held-out validation parity suite of $200$ configurations at $64 \times 64$ pixels, drawn with the same sampler as the test parity suite in Section~\ref{sec:experiments} but from the validation split, and spanning all four clinical modalities.
Ranked by validation $\MAE$, seed $29$ achieved $0.0092$ ($R^2 = 0.998$), seed $47$ achieved $0.0098$ ($R^2 = 0.998$), and seed $11$ achieved $0.011$ ($R^2 = 0.998$).
We used the middle run (seed $47$) for all experiments reported in this brief, so the reported results do not come from the best of the three.
Table~\ref{tab:validation_selection} summarizes the validation metrics across all three seeds, and Figure~\ref{fig:val_parity} shows the validation parity plot for the selected median model.

\begin{table}[!htbp]
\centering
\caption{Validation accuracy of the three training seeds, ranked by mean absolute error.
Each model was evaluated on 200{} validation configurations at $64 \times 64$ pixels.
Errors compare $\surrGDF / \dimN$ with $\mcGDF / \dimN$.
The maximum error is the largest absolute deviation between the two over the configurations.
The selected median model is in bold.}
\label{tab:validation_selection}
\setlength{\tabcolsep}{4.0pt}
\begin{tabularx}{\linewidth}{c*{3}{>{\centering\arraybackslash}X}}
\toprule
Seed & $R^2$ & $\MAE$ & Max.\ error \\
\midrule
29 & 0.998 & 0.0092 & 0.0583 \\
\textbf{47} & \textbf{0.998} & \textbf{0.0098} & \textbf{0.0577} \\
11 & 0.998 & 0.011 & 0.0522 \\
\bottomrule
\end{tabularx}

\end{table}

\clearpage

\section{Uncertainty of the Selection Excess}\label{sec:appendix_selection_uncertainty}
This appendix defines the wavelet noise estimate and the criterion excess used in Section~\ref{sec:experiments}, and derives the standard error of the excess.
We evaluate SURE~\eqref{eq:sure_risk} and MDP~\eqref{eq:mdp_criterion} on the $25$ grid nodes and do not interpolate.
Surrogate and reference selections use the same observation, grid nodes, and wavelet noise estimate~\eqref{eq:selection_wavelet_mad}.

\paragraph{Noise estimate.}
The noise estimate targets the total noise level of $\obsY$, which comprises the added noise and the native acquisition noise of the images.
We apply the orthonormal Haar diagonal filter to nonoverlapping $2 \times 2$ blocks of $\obsY$, retain $n_{\mathrm{HH}} = 1024$ coefficients $h_j$ from the finest HH subband, and estimate the noise standard deviation by
\begin{equation}\label{eq:selection_wavelet_mad}
\noiseSigmaMAD = \frac{\operatorname{median}_{j=1,\ldots,n_{\mathrm{HH}}}\abs{h_j}}{\Phi^{-1}(3/4)},
\end{equation}
where $\Phi$ is the standard normal cumulative distribution function.
At $64 \times 64$ pixels the coefficient budget equals the entire HH subband.
A fixed budget keeps the relative standard error of the noise estimate the same at every resolution, as the resolution-dependent probe count does for the Monte Carlo standard error (Appendix~\ref{sec:appendix_calibration}).
At larger sizes we use only $n_{\mathrm{HH}}$ of the HH coefficients, drawn uniformly without replacement by a pseudorandom generator.
We initialize the generator with the seed $0$ for every image, so all images of one size use the same coefficient positions.
The estimate enters both criteria in~\eqref{eq:sure_risk} and~\eqref{eq:mdp_criterion}, so it also moves the selected candidate.

\paragraph{Noise-estimate standard error.}
We approximate the $n_{\mathrm{HH}}$ coefficients $h_j$ in~\eqref{eq:selection_wavelet_mad} as independent Gaussian samples at the total noise level, and write $z=\Phi^{-1}(3/4)$.
The sample median of $\abs{h_j}$ is asymptotically normal, so the estimator in~\eqref{eq:selection_wavelet_mad}, which divides it by $z$, has asymptotic relative variance $\pi e^{z^2}/(8 z^2 n_{\mathrm{HH}})$~\cite{rousseeuw1993}.
First-order propagation of the square multiplies this by four, so the standard error of the squared estimate is
\begin{equation}\label{eq:selection_mad_se}
\SE[\noiseSigmaMAD^2] \approx \noiseSigmaMAD^2\sqrt{\frac{5.442}{n_{\mathrm{HH}}}}.
\end{equation}
Fine-scale image structure also enters the HH subband and biases $\noiseSigmaMAD$ upward.
This standard error covers the sampling variation but not the bias.

\paragraph{Criterion excess.}
For either selection criterion, $\regParamOptSurr$ and $\regParamOptMC$ denote the surrogate-selected and Monte Carlo-selected candidates.
The reference objectives are $L_{\mathrm{SURE}}(\regParam)=\mcSURE(\regParam)$ and $L_{\mathrm{MDP}}(\regParam)=\abs{\mcMDP(\regParam)-1}$.
For $Q\in\{\mathrm{SURE},\mathrm{MDP}\}$ the reference selection minimizes $L_Q$ over the grid, and the excess under surrogate selection is $D_Q=L_Q(\regParamOptSurr)-L_Q(\regParamOptMC)\geq 0$.

\paragraph{Sources of uncertainty.}
We propagate two sources of uncertainty into each excess: the Monte Carlo probe errors in the reference GDF and the sampling variation of $\noiseSigmaMAD$.
The residual stays at its observed value.
We write $\SE[\mcGDF(\regParam)]$ for the probe standard error of the reference GDF (Appendix~\ref{sec:appendix_calibration}).
The probe errors are independent across candidates and of $\noiseSigmaMAD$, so only the shared noise estimate couples the two selections.

\paragraph{SURE excess standard error.}
First-order propagation for distinct candidates gives
\begin{equation}\label{eq:selection_sure_difference}
\begin{split}
\SE[D_{\mathrm{SURE}}]^2=\frac{4}{\dimN^2}\Big(&\noiseSigmaMAD^4\big(\SE[\mcGDF(\regParamOptSurr)]^2+\SE[\mcGDF(\regParamOptMC)]^2\big)\\
&+\big(\mcGDF(\regParamOptSurr)-\mcGDF(\regParamOptMC)\big)^2\,\SE[\noiseSigmaMAD^2]^2\Big).
\end{split}
\end{equation}
The second term depends on the coefficient budget $n_{\mathrm{HH}}$ through $\SE[\noiseSigmaMAD^2]$ and not on the probe count, so additional probes do not reduce it.
At $128 \times 128$ and $224 \times 224$ pixels, this term is larger than a full-subband estimate would give.

\paragraph{MDP excess standard error.}
For a grid parameter $\regParam$, first-order propagation gives the standard error
\begin{equation}\label{eq:selection_mdp_se}
\SE[\mcMDP(\regParam)]^2
=\mcMDP(\regParam)^2\left(\frac{\SE[\mcGDF(\regParam)]^2}{(\dimN-\mcGDF(\regParam))^2}+\frac{\SE[\noiseSigmaMAD^2]^2}{\noiseSigmaMAD^4}\right).
\end{equation}
Let $R_{\mathrm{surr}}=\mcMDP(\regParamOptSurr)$ and $R_{\mathrm{MC}}=\mcMDP(\regParamOptMC)$, with standard errors $u_{\mathrm{surr}}$ and $u_{\mathrm{MC}}$ from~\eqref{eq:selection_mdp_se}.
Unlike $L_{\mathrm{SURE}}$, the objective $L_{\mathrm{MDP}}$ contains an absolute value.
Linear propagation fails when $\abs{R-1}$ is comparable to $u$, because the error can change the sign of the deviation.
We therefore model the MDP ratio errors as a jointly Gaussian pair $(e_{\mathrm{surr}},e_{\mathrm{MC}})$ with zero mean and covariance matrix
\begin{equation}\label{eq:selection_mdp_covariance}
\bm{\Sigma}=
\begin{pmatrix}
u_{\mathrm{surr}}^2 & c \\
c & u_{\mathrm{MC}}^2
\end{pmatrix},
\qquad
c=R_{\mathrm{surr}}R_{\mathrm{MC}}\,\frac{\SE[\noiseSigmaMAD^2]^2}{\noiseSigmaMAD^4},
\end{equation}
with correlation $\rho=c/(u_{\mathrm{surr}}u_{\mathrm{MC}})$.
When the noise term in~\eqref{eq:selection_mdp_se} dominates the probe term, the correlation $\rho$ approaches $1$.
We define the random difference of absolute deviations and its standard error by
\begin{equation}\label{eq:selection_mdp_folded_uncertainty}
W=\abs{R_{\mathrm{surr}}-1+e_{\mathrm{surr}}}-\abs{R_{\mathrm{MC}}-1+e_{\mathrm{MC}}},
\qquad
\SE[D_{\mathrm{MDP}}]=\sqrt{\varOp(W)}.
\end{equation}
We write $e_{\mathrm{surr}}=u_{\mathrm{surr}}Z$ with $Z$ standard normal.
Given $Z$, the first term in $W$ is fixed, and $e_{\mathrm{MC}}$ is normal with conditional mean $\rho u_{\mathrm{MC}}Z$ and conditional variance $u_{\mathrm{MC}}^2(1-\rho^2)$.
Writing $\delta(Z)=R_{\mathrm{MC}}-1+\rho u_{\mathrm{MC}}Z$ and $\kappa=u_{\mathrm{MC}}\sqrt{1-\rho^2}$, the second term is then folded normal with mean and variance~\cite{leone1961}
\begin{equation}\label{eq:selection_folded_moments}
m(Z)=\kappa\sqrt{2/\pi}\,\exp\!\big(-\delta(Z)^2/(2\kappa^2)\big)+\delta(Z)\big[2\Phi\big(\delta(Z)/\kappa\big)-1\big],
\qquad
s^2(Z)=\delta(Z)^2+\kappa^2-m(Z)^2.
\end{equation}
The law of total variance gives
\begin{equation}\label{eq:selection_mdp_total_variance}
\varOp(W)=\expected\big[s^2(Z)\big]+\varOp\big(\abs{R_{\mathrm{surr}}-1+u_{\mathrm{surr}}Z}-m(Z)\big),
\end{equation}
where both moments over $Z$ are one-dimensional integrals that we evaluate by adaptive Gauss--Kronrod quadrature~\cite{piessens1983}, with breakpoints at the folds of both absolute values.

\paragraph{Standardized excess.}
We report each excess in units of its propagated standard error, as the ratio $D_Q/\SE[D_Q]$.
For identical selections, $D_Q=0$ and $\SE[D_Q]=0$, and we set the ratio to zero.
The standard error includes the Monte Carlo probe variance and the sampling variance of $\noiseSigmaMAD$.
It omits the solver truncation error and the finite-difference error of the reference, which Appendix~\ref{sec:appendix_calibration} calibrates against the probe standard error.
It also omits the bias of $\noiseSigmaMAD$ from image structure and the correlation of $\noiseSigmaMAD$ with the residual, and it treats the selected candidates as fixed.
Because $D_Q\geq 0$ by construction, the ratio has no standard-normal reference distribution.
The ratio therefore expresses the excess on the scale of the modeled noise, but it is not a test statistic or a confidence interval.

\clearpage

\section{Multi-Scale Sweeps and Reconstructions}\label{sec:appendix_sweeps}
This appendix shows the regularization sweeps and the selected reconstructions for all $12$ test sweeps, which span four clinical modalities and three noise tiers.
We show them at the training size of $64 \times 64$ pixels and at $128 \times 128$ and $224 \times 224$ pixels, which the surrogate did not see during training.
All surrogate predictions come from one model, the seed with the median validation MAE (Appendix~\ref{sec:appendix_validation}).
Each image size has two full-page figures, a sweep figure and a gallery figure, and both show the same sweeps.
In the sweep figure, rows are modalities, columns are noise tiers, and the horizontal axis is the noise-scaled regularization weight $\regParam / \noiseSigma$.
As in Section~\ref{sec:experiments}, $\noiseSigma$ is the wavelet estimate of the noise level.
The left axis shows normalized GDF from the Monte Carlo reference with standard-error bars, from the neural surrogate, and from the Tikhonov anchor that the surrogate receives as an input feature.
The right axis shows the SURE risk, normalized by the MAD noise variance, and the MDP ratio, each computed from both GDF estimates.
Vertical lines mark the regularization parameters $\regParamOptMC$ and $\regParamOptSurr$ that each criterion selects.
The gallery figure shows, for each sweep, the clean image, the observation, and the TV reconstructions at these four selected parameters.
When the Monte Carlo reference and the surrogate select the same grid point, the gallery draws that reconstruction once, centered between the two column headings.

\clearpage

\begin{figure*}[!p]
\centering
{\footnotesize\bfseries Spatial Resolution: $64 \times 64$ pixels \enspace$\cdot$\enspace Regularization Sweeps\par}
\includegraphics{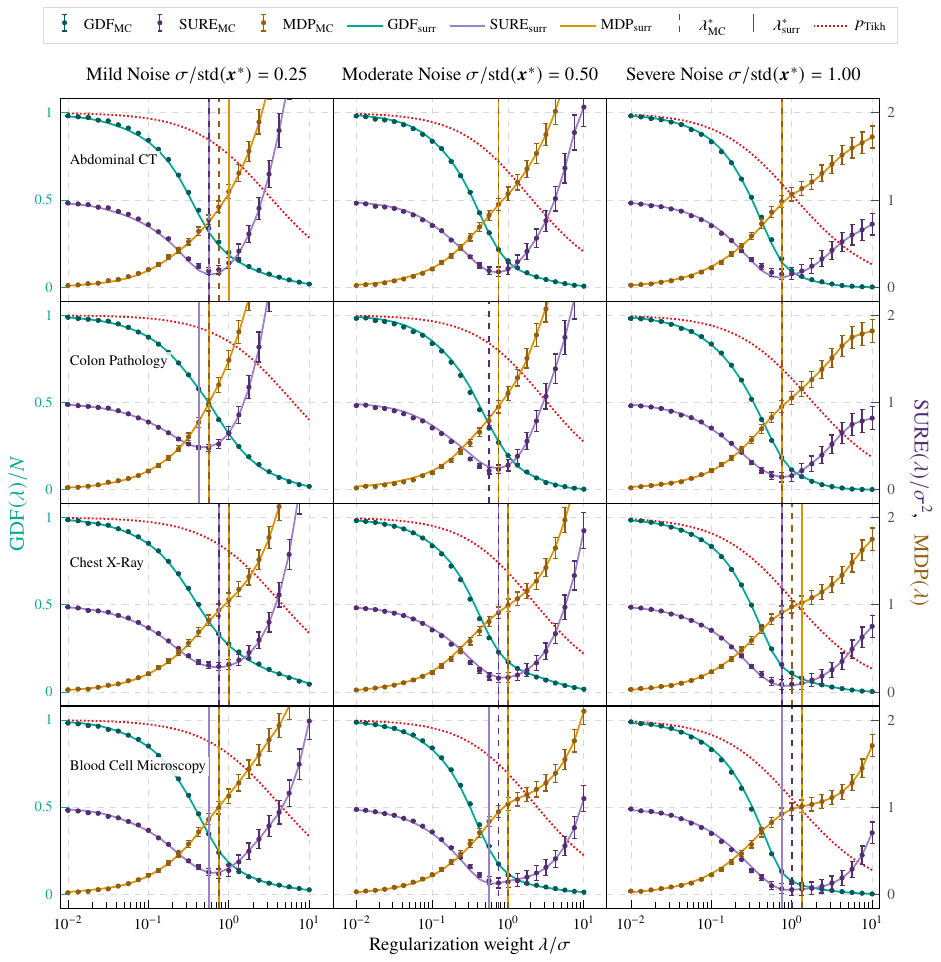}

\end{figure*}

\clearpage

\begin{figure*}[!p]
\centering
{\footnotesize\bfseries Spatial Resolution: $64 \times 64$ pixels \enspace$\cdot$\enspace Reconstructions at Selected Parameters\par}
\vspace{0.5em}
\includegraphics{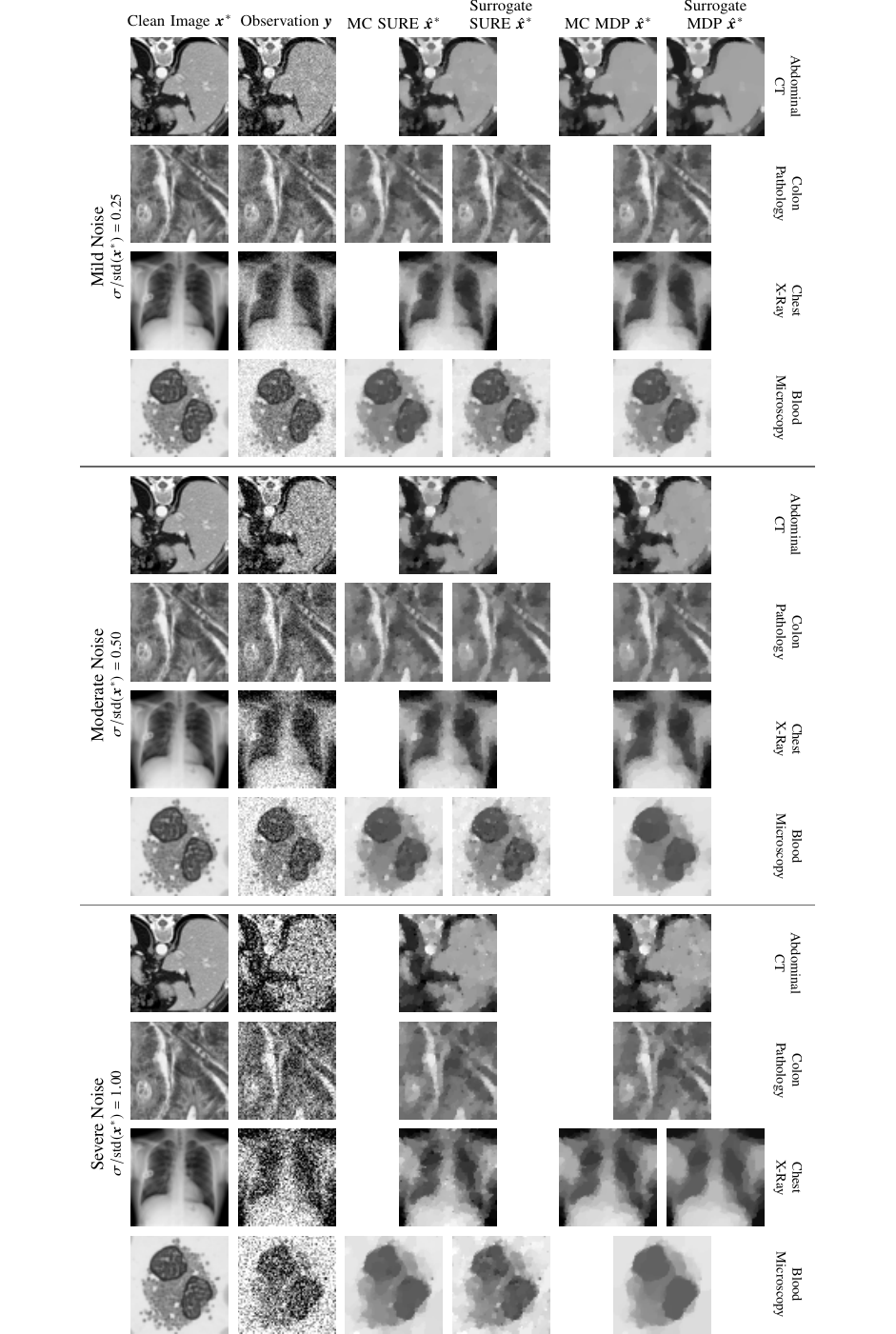}

\end{figure*}

\clearpage

\begin{figure*}[!p]
\centering
{\footnotesize\bfseries Spatial Resolution: $128 \times 128$ pixels \enspace$\cdot$\enspace Regularization Sweeps\par}
\includegraphics{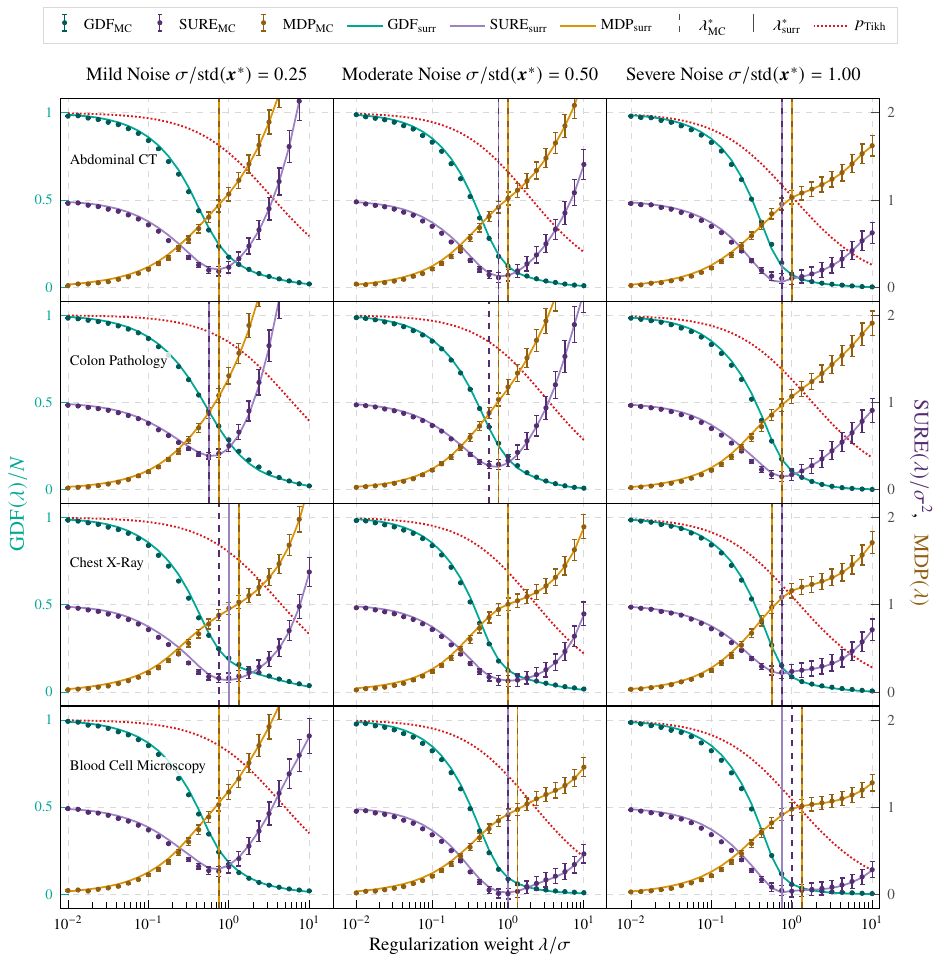}

\end{figure*}

\clearpage

\begin{figure*}[!p]
\centering
{\footnotesize\bfseries Spatial Resolution: $128 \times 128$ pixels \enspace$\cdot$\enspace Reconstructions at Selected Parameters\par}
\vspace{0.5em}
\includegraphics{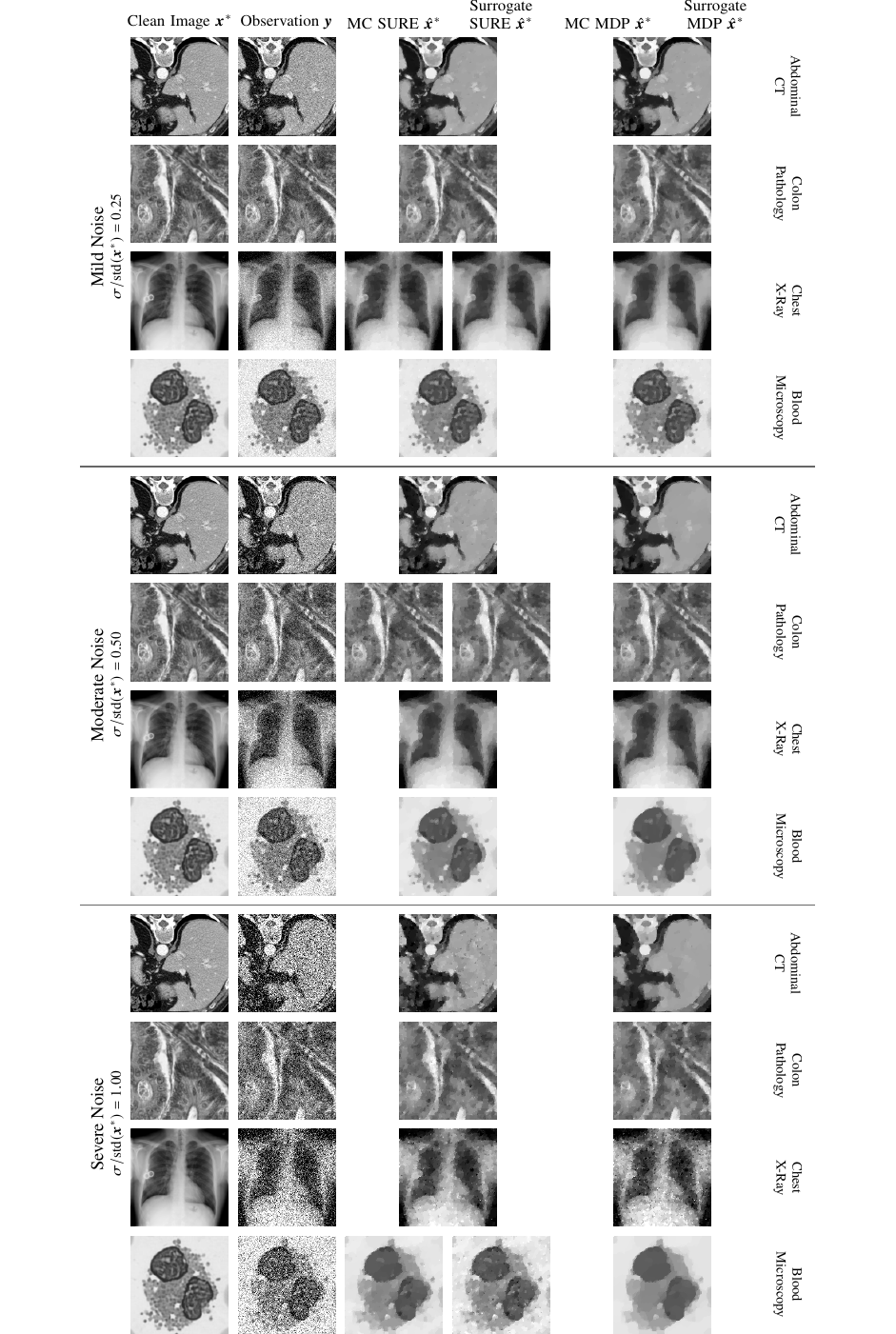}

\end{figure*}

\clearpage

\begin{figure*}[!p]
\centering
{\footnotesize\bfseries Spatial Resolution: $224 \times 224$ pixels \enspace$\cdot$\enspace Regularization Sweeps\par}
\includegraphics{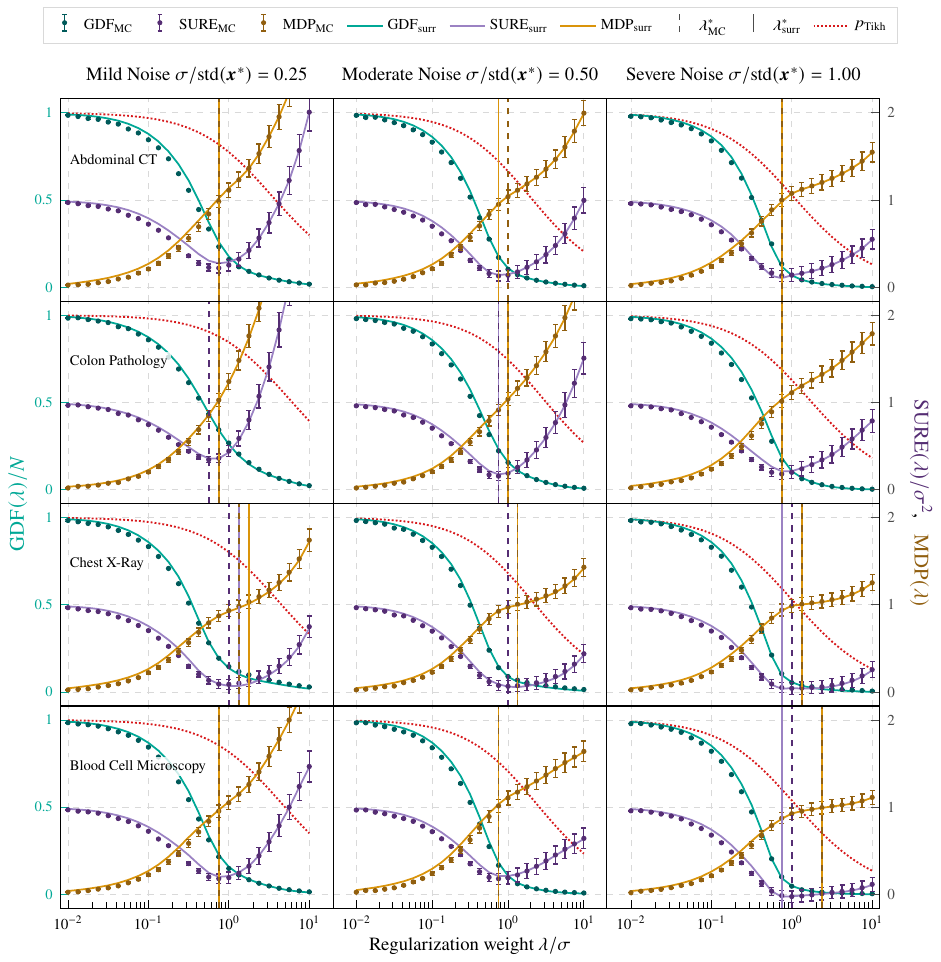}

\end{figure*}

\clearpage

\begin{figure*}[!p]
\centering
{\footnotesize\bfseries Spatial Resolution: $224 \times 224$ pixels \enspace$\cdot$\enspace Reconstructions at Selected Parameters\par}
\vspace{0.5em}
\includegraphics{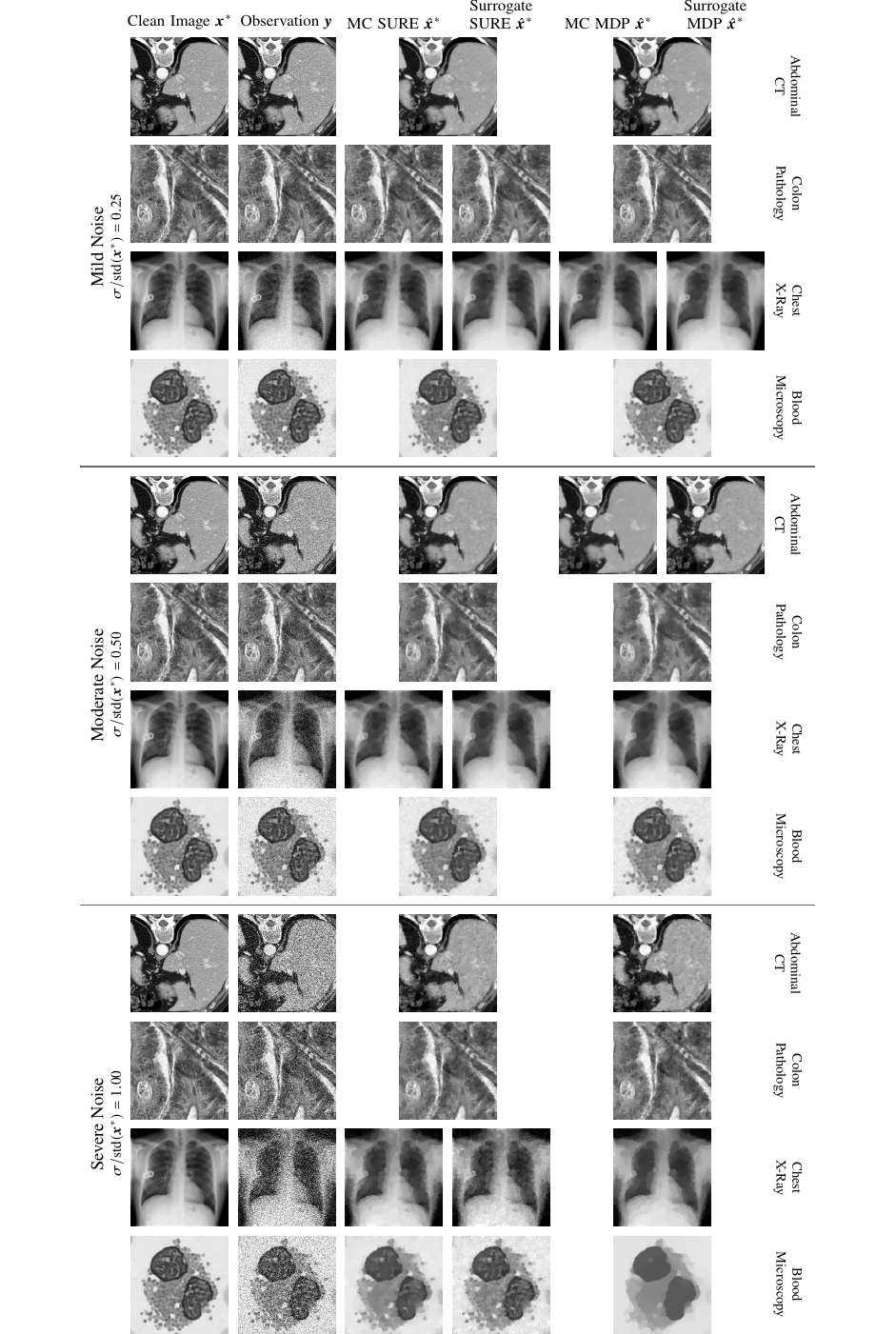}

\end{figure*}

\end{document}